\documentclass[11pt]{article}
\newif\ifqwenexistingstyle
\IfFileExists{colm2024_conference.sty}{%
  \qwenexistingstyletrue
  \usepackage{colm2024_conference}
}{%
  \usepackage[a4paper,margin=27mm]{geometry}
}
\usepackage[T1]{fontenc}
\usepackage[utf8]{inputenc}
\usepackage[english]{babel}
\usepackage{tgpagella}
\usepackage{microtype}
\usepackage{amsmath,amssymb}
\usepackage{graphicx}
\usepackage{booktabs,tabularx,array}
\usepackage{xcolor}
\usepackage{caption,subcaption}
\usepackage{listings}
\usepackage{float}
\usepackage[section]{placeins}
\usepackage{hyperref}
\usepackage{adjustbox}
\usepackage{multirow}
\usepackage{multicol}
\usepackage{pifont}
\DeclareRobustCommand{\authormailmark}{\text{\ding{41}}}
\newcommand{\authorsymbolnote}[2]{%
  \begingroup
  \renewcommand{\thefootnote}{#1}%
  \footnote{#2}%
  \addtocounter{footnote}{-1}%
  \endgroup}
\ifqwenexistingstyle
  \setcitestyle{numbers,square}
  \makeatletter
  \renewcommand{\@maketitle}{%
    \begin{center}
    {\Large\bfseries\@title\par}\vspace{1em}
    {\normalsize\@author\par}\vspace{0.5em}
    \end{center}\vspace{1em}\thispagestyle{firstpage}}
  \makeatother
  \fancypagestyle{firstpage}{%
    \fancyhf{}\lhead{\includegraphics[height=20pt]{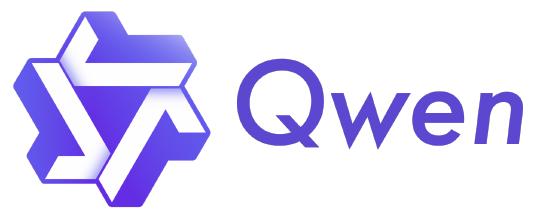}}\rhead{December 2026}\cfoot{\thepage}}
\fi
\hypersetup{colorlinks=true,linkcolor=teal,citecolor=teal,urlcolor=teal}
\definecolor{codebackground}{RGB}{247,249,249}
\newcommand{\framework}{Qwen-SVG}
\title{Qwen-SVG: Unified Vision-Language-Audio \\
Generation via Pure Code Representation}

\author{Qwen-Image Team}

\begin{document}
\maketitle

\begin{abstract}
Language conveys meaning through characters, images and videos capture appearance and motion in pixels, and audio records sound as a waveform. Of these representations, only language has explicit semantics at the level of words and phrases. Multimodal models typically compress visual and acoustic signals into latent representations and then learn to align them with language. To bridge this semantic gap in different representations, we propose executable code as a shared representation. Its elements specify what to render and expose the parameters that control the result. Building on this insight, we introduce \textbf{\framework{}}, which unifies vision, language, and audio generation in a single code generation problem. CodeLanguage represents multilingual text as typeset characters or calligraphic outlines. CodeImage describes objects with paths and gradients, and CodeVideo specifies how those objects move. To bring speech, sound effects, and music into the same code document, we introduce CodeAudio, a compact representation based on the modified discrete cosine transform. A JavaScript renderer synthesizes the waveform from quantized cosine coefficients, adjustable gains, and band energies stored in the code. Across nine tasks, we demonstrate how a common code-generation formulation supports unified multimodal generation. The homepage link is \url{https://github.com/QwenLM/Qwen-SVG}.
\end{abstract}

\section{Introduction}
\label{sec:introduction}

Vision, language, and audio serve as fundamental dimensions of multimodal artificial intelligence~\cite{anygpt,chameleon,wang2024emu3,zhou2024transfusion,wu2024nextgpt}, capturing distinct facets of human experience. Specifically, vision captures spatial appearance~\cite{wu2025qwen,cao2025hunyuanimage,zhao2026qwen} and temporal motion~\cite{singer2023makeavideo,kong2024hunyuanvideo,ma2025step}, language encodes semantic concepts, and audio conveys acoustic dynamics~\cite{audiolm,rouard2026calm}. Among these three modalities, only language is inherently stored in a naturally explicit semantic format. In contrast, audio is merely a physical characterization of sound wave amplitudes, and vision is a representation of raw pixel grids. This representational discrepancy necessitates that raw audio and visual signals are often compressed and encoded into compact latent spaces~\cite{encodec,ji2025wavtokenizer,rombach2022ldm,yang2025cogvideox} to extract meaningful features. However, compared to the explicit semantics of language, the encoding of audio and vision merely yields implicit semantics, lacking interpretability. Consequently, multimodal generative models require substantial computational costs to train the alignment across these disparate semantic levels.

\begin{figure}[!tp]
  \centering
  \vspace{-4mm}\includegraphics[width=\textwidth,keepaspectratio]{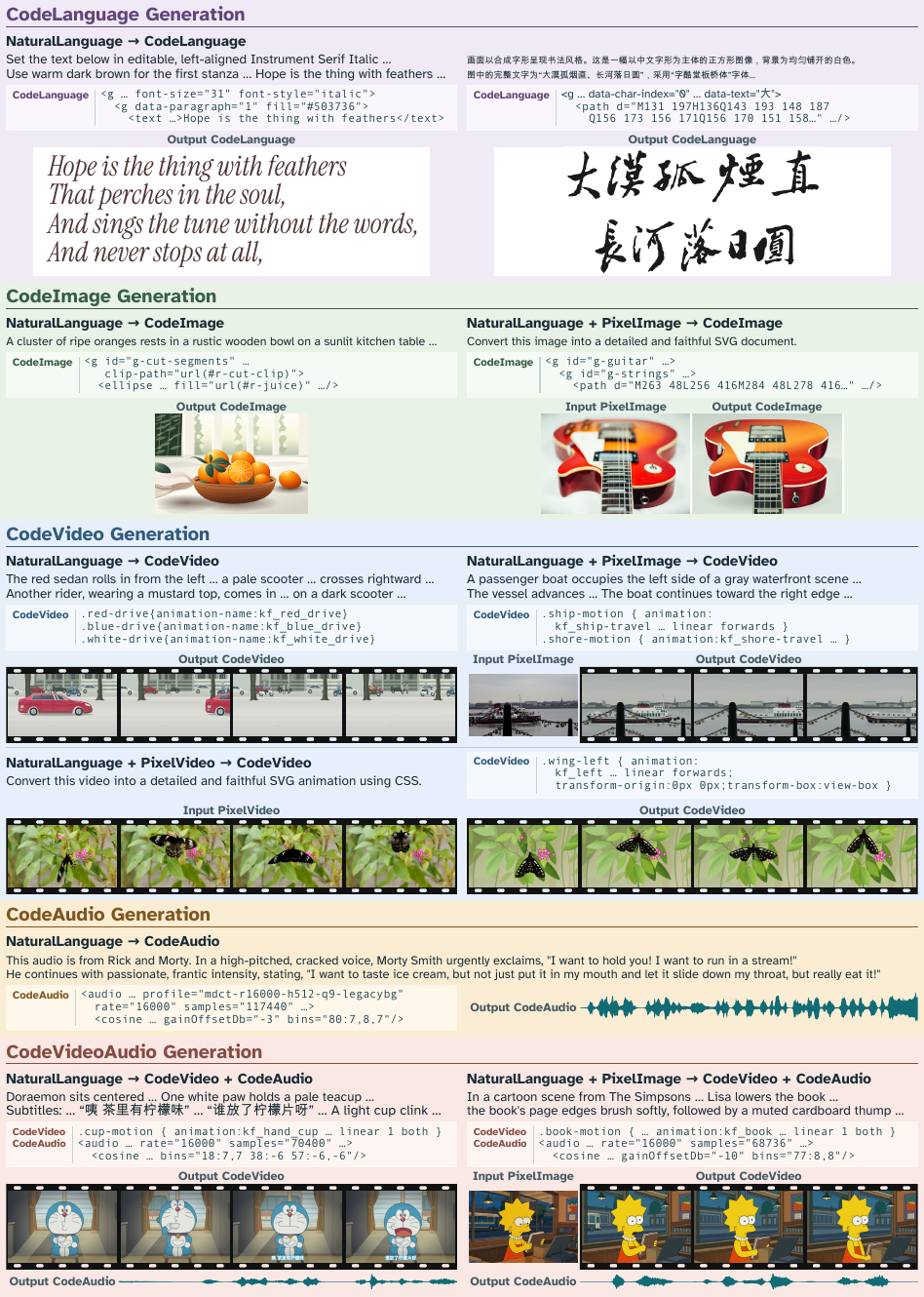}
  \vspace{-6mm}
  \caption{\textbf{Unified multimodal code generation with \framework{}.}
    \textbf{CodeLanguage} typesets an English poem as editable text and draws a Chinese couplet with glyph contours.
    \textbf{CodeImage} renders a bowl of oranges from a description and converts a guitar photograph into vector paths.
    \textbf{CodeVideo} animates street traffic from text, sets a passenger boat in motion from a still image, and recreates a butterfly's wingbeats from a reference video.
    \textbf{CodeAudio} synthesizes a cartoon character's speech from a description of the words and their delivery.
    \textbf{CodeVideo and CodeAudio} turn a text prompt into a scene in which a character raises a teacup and asks who added the lemon, and a prompt paired with a reference image into a scene in which a girl lowers a book into a box with a soft thump.}
  \label{fig:showcase}
\end{figure}

In this paper, we attempt to fundamentally bridge the semantic gap across vision, language, and audio. 
Rather than devoting extensive efforts to learning representational alignment~\cite{girdhar2023imagebind}, we conceptualize vision, language, and audio under a unified pure code representation that inherently possesses interpretable, explicit semantics. 
While language is naturally amenable to code representation, extending this paradigm to audio and vision presents significant challenges. 
For audio, although syllable-based code representations exist, their application domains remain highly restricted, failing to handle the complex real-world scenarios like music, speech, and environmental sounds. 
For vision, while preliminary representations like Scalable Vector Graphics (SVG)~\cite{svg2,deepsvg,diffvg,rodriguez2025starvector} have emerged, their primary application scenarios are predominantly confined to simple image icons, rendering them inadequate for depicting complex real-world scenes and dynamic video content.

Building on this insight, we introduce \textbf{\framework{}}, a code-centric system for unified multimodal generation across vision, language, and audio. Our core design is a pure code representation applied consistently across all three modalities:

\begin{itemize}
\item \textbf{Vision:} Images and videos are represented purely in code, supporting both static path rendering and dynamic motion generation~\cite{svg2,hu2023vectortalker,liang2026vanim}. Rather than restricting to simple icons, we extend our scope to more complex real-world scenarios and animated rendering. To this end, we employ a richer set of attributes, such as using \texttt{<LinearGradient>} to represent lighting, shadow, and materials, and \texttt{<animateTransform>} to control translation, rotation, and deformation.

\item \textbf{Language:} We also represent multilingual text purely in code, supporting both standard font typesetting and artistic calligraphy rendering~\cite{sesay2026handwritingagent,park2026onoff,wang2026hierarchical,luo2024callirewrite,guo2025stroke,guo2026three}. We learn a diverse range of typefaces, utilizing the \texttt{<text>} tag for standard typography and the \texttt{<path>} element for precise, artistic calligraphy rendering.

\item \textbf{Audio:}  To address the absence of a unified coded audio representation for speech, sound, and music, we propose CodeAudio, a highly compressed audio representation. Our Code-oriented Discrete Cosine Transform (C-DCT) employs the Modified Discrete Cosine Transform (MDCT)~\cite{princen1987mdct} to decompose overlapping windows of audio into cosine components. We utilize custom HTML \texttt{<audio>} tags, wherein \texttt{<cosine>} elements store frame timestamps, frequency indices, quantized coefficients, and adjustable gains. At playback, a renderer written entirely in JavaScript parses these tags, applies the inverse transform, and performs an overlapping-add synthesis to reconstruct the waveform entirely from the codes.
\end{itemize}

Through the aforementioned designs, we represent vision, language, and audio within a unified code representation. Consequently, generative tasks across these modalities can be directly formulated as unified code generation problems. For clarity, we denote the code representations of language, image, video, and audio as CodeLanguage, CodeImage, CodeVideo, and CodeAudio, respectively. Based on this formulation, we support several distinct generative tasks: 
NaturalLanguage-to-CodeLanguage,
NaturalLanguage-to-CodeImage, 
NaturalLanguage-PixelImage-to-CodeImage, 
NaturalLanguage-to-CodeVideo, 
NaturalLanguage-PixelImage-to-CodeVideo, 
NaturalLanguage-PixelVideo-to-CodeVideo,
NaturalLanguage-to-CodeAudio,
NaturalLanguage-to-CodeVideo-CodeAudio,
NaturalLanguage-PixelImage-to-CodeVideo-CodeAudio, as shown in Figure~\ref{fig:showcase}. 
\section{Related Work}
\label{sec:related}
\subsection{Multilingual Text Rendering}
In font-based typesetting, a character string remains editable independently of its appearance. An SVG text element, for example, stores the string and its layout attributes, while a path can specify the glyph outline directly~\cite{svg2}. WebSight reconstructs HTML from webpage screenshots~\cite{laurencon2024websight}, and Design2Code evaluates how well generated webpages reproduce a reference layout~\cite{si2025design2code}. SliDer recovers individual text and image elements from a slide screenshot and assembles them into editable SVG~\cite{hazimeh2026slider}. 

Stroke-based calligraphy models describe how the pen moves as it forms a character.
Given examples of a writer's style, Write Like You generates online Chinese handwriting one stroke at a time~\cite{tang2021writelikeyou}, while HandwritingAgent generates each character as an ordered sequence of vector strokes~\cite{sesay2026handwritingagent}.
DeepCalliFont jointly generates a calligraphic glyph image and a writing trajectory that records whether successive strokes are visibly connected~\cite{liu2024deepcallifont}.
OnOff predicts successive pen positions and pen states from text and a style reference, then renders the trajectory with a differentiable brush model~\cite{park2026onoff}.
Other methods recover trajectories from existing images. Chao et al. predict successive trajectory points from a single brushstroke image~\cite{chao2020strokes}, while Wang et al. infer the stroke order of a handwritten Chinese character and reconstruct a continuous path for each stroke~\cite{wang2026hierarchical}.
For robotic brush calligraphy, CalliRewrite infers a plausible stroke sequence from a calligraphic glyph and refines the trajectories for execution~\cite{luo2024callirewrite}, while Gan2CS composes learned stroke motions into characters~\cite{wang2024gan2cs}.
Guo et al. model the initiation, execution, and completion of each stroke~\cite{guo2025stroke} and later incorporate brush pressing depth to plan three-dimensional trajectories~\cite{guo2026three}.

\subsection{Audio Generation}
Audio synthesis methods give the generator different quantities to predict. Lapped transform coding represents overlapping signal blocks with cosine coefficients~\cite{princen1987mdct}. MPEG-4 Structured Audio pairs instrument programs with timed score events~\cite{vercoe1998structured}, and DDSP exposes parameters such as harmonic amplitudes and the spectrum of filtered noise~\cite{ddsp}. Neural codecs provide learned representations: EnCodec maps waveforms to discrete acoustic codes that a neural decoder converts back into audio~\cite{encodec}, and WavTokenizer uses a single codebook to represent audio at 40 or 75 tokens per second~\cite{ji2025wavtokenizer}. For speech synthesis, VALL-E predicts acoustic tokens from text and a short recording of the target speaker~\cite{wang2023valle}. NaturalSpeech 3 predicts phoneme durations and separate codes for prosody, content, and acoustic detail, taking timbre from the reference speech~\cite{ju2024naturalspeech3}. F5-TTS learns a velocity field over continuous mel spectrograms conditioned on text and a transcribed speech prompt~\cite{chen2025f5tts}. For audio continuation, AudioLM extends a short speech or piano prompt by predicting discrete tokens~\cite{audiolm}, while CALM generates speech or music one continuous latent frame at a time~\cite{rouard2026calm}. For environmental sounds, AudioGen predicts acoustic tokens from text~\cite{kreuk2023audiogen}, and TangoFlux uses text and a target duration to guide a flow over continuous audio latents~\cite{hung2026tangoflux}. MusicGen conditions acoustic token prediction on text and optionally on a melody~\cite{copet2023musicgen}. For song generation, YuE interleaves predictions of vocal and accompaniment tokens given lyrics~\cite{yuan2026yue}. Given lyrics and a style prompt, YuE2 can first write an editable score specifying melody and harmony in ABC notation, then predict discrete semantic music tokens and generate continuous acoustic latents through flow matching~\cite{yuan2026yue2}.

\subsection{Image and Video Generation}
Diffusion models generate raster images by progressively denoising~\cite{ho2020ddpm,lipman2022flow}. ADM steers this process toward a target class using classifier gradients~\cite{dhariwal2021adm}, while GLIDE uses classifier-free guidance to steer sampling with a caption~\cite{nichol2022glide}. Imagen feeds embeddings from a frozen language model to a cascade of diffusion models~\cite{saharia2022imagen}, while DALL\textperiodcentered E~2 first predicts a CLIP image embedding from the caption and uses it to condition a diffusion decoder~\cite{ramesh2022unclip}. Latent diffusion moves denoising into the compressed space of an image autoencoder~\cite{rombach2022ldm}. DiT uses a transformer to denoise patches in that space~\cite{peebles2023dit}, enabling scalability to billions of parameters~\cite{esser2024sd3,chen2024pixart,li2024hunyuan,wu2025qwen,cao2025hunyuanimage,zhao2026qwen,xu2026qwen,yin2026qwen,yin2026qwen15}.

Video diffusion models extend denoising across time by modeling a sequence of frames jointly~\cite{ho2022vdm,bartal2024lumiere,kong2024hunyuanvideo,ma2025step}. Imagen Video alternates spatial and temporal super-resolution to increase resolution and frame rate~\cite{ho2022imagenvideo}. Make-A-Video learns appearance from image--text pairs and motion from uncaptioned videos~\cite{singer2023makeavideo}. Stable Video Diffusion likewise starts with image pretraining, then trains on video before fine-tuning on high-quality clips~\cite{blattmann2023svd}. CogVideoX compresses both space and time with a 3D autoencoder and models the resulting latents with an expert transformer~\cite{yang2025cogvideox}. Wan scales video diffusion transformers through joint training on images and videos~\cite{wan2025wan}.

Joint audiovisual generators model the timing of sounds alongside the appearance and motion of a scene. Sounding Video Generator autoregressively predicts discrete tokens for video frames and audio spectrograms from text~\cite{liu2024sounding}. MM-Diffusion couples audio and video denoisers to generate aligned pairs from noise~\cite{ruan2023mmdiffusion}, while Seeing and Hearing uses a shared ImageBind~\cite{girdhar2023imagebind} embedding space to guide two pretrained generators during sampling~\cite{xing2024seeing}. AV-DiT adapts a single pretrained image diffusion transformer to both modalities~\cite{wang2025avdit}. Ovi and LTX-2 coordinate separate audio and video transformers through bidirectional cross-attention~\cite{low2025ovi,hacohen2026ltx2}. 

Code-centric approaches represent images through editable shapes and drawing commands. DeepSVG models sequences of SVG commands to generate and interpolate vector icons~\cite{deepsvg}. Using differentiable rasterization, diffvg fits vector paths and colors to a target image~\cite{diffvg}, while StarVector generates SVG source directly from an image or a text prompt~\cite{rodriguez2025starvector}. Vector animation extends this representation over time by specifying how individual shapes move or deform. VectorTalker uses facial landmarks predicted from input speech to deform the paths of a vector portrait~\cite{hu2023vectortalker}. VAnim translates motion instructions into sparse updates to a persistent SVG document tree, preserving the identity of each element as its geometry changes~\cite{liang2026vanim}. 

\subsection{Unified Multimodal Generation}
Several systems unify modalities through next-token prediction. AnyGPT models text, images, speech, and music as discrete sequences~\cite{anygpt}. Chameleon generates interleaved text and image tokens~\cite{chameleon}, and Emu3 predicts discrete tokens for text, images, and video~\cite{wang2024emu3}. Other systems share a language model while varying how they represent and generate the output. Transfusion combines next-token prediction for text with diffusion over continuous image patches in one transformer~\cite{zhou2024transfusion}. NExT-GPT generates text directly and emits modality-specific signal tokens whose representations condition separate image, video, and audio diffusion decoders~\cite{wu2024nextgpt}. On the contrary, we represent all these signals using pure code, completely eliminating the representation gap between different modalities, which not only naturally aligns with the autoregressive nature of large language models but also gives these representations real semantic meaning.
\section{Unified Multimodal Code Representation}
\label{sec:method}
\begin{figure}[H]
  \centering
  \includegraphics[width=\linewidth]{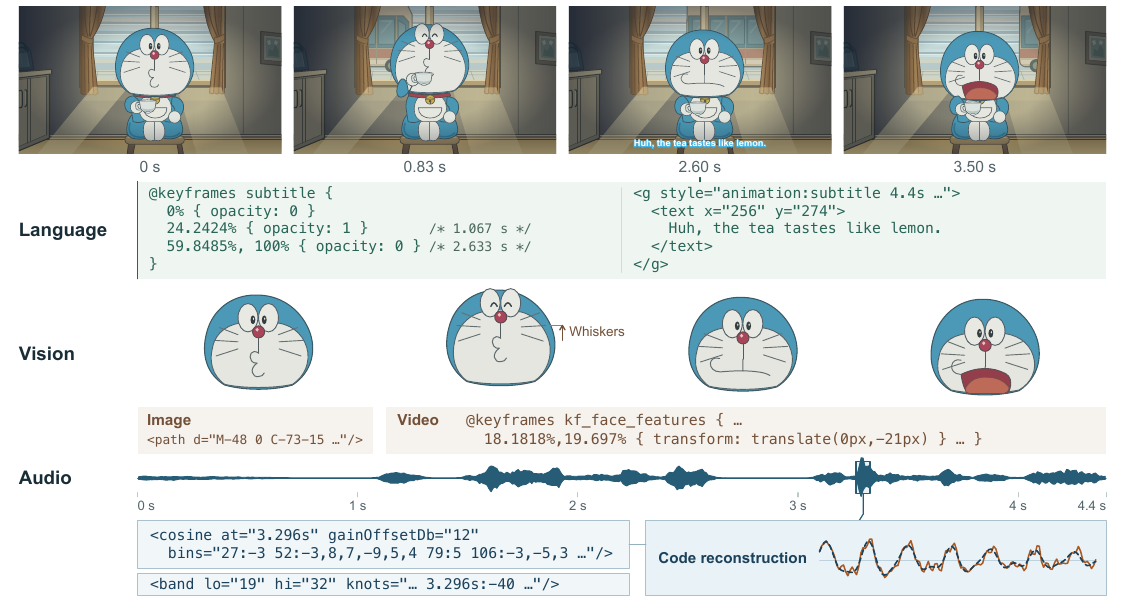}
  \caption{One code document renders a 4.4-second scene. In the Language row, the \texttt{<text>} element holds the subtitle, and CSS keyframes on its parent group make it visible from 1.067 to 2.633~s. The Vision row isolates the head across four frames, showing raised whiskers and closed eyes at 0.83~s and an open mouth at 3.50~s. The Audio inset compares the rendered speech waveform (solid) with the sum of the windowed cosine components listed in the code excerpt (dashed blue).}
  \label{fig:code-overview}
  \label{fig:basis-correspondence}
\end{figure}

\framework{} uses a unified pure-code representation for vision, language, and audio. Its explicit semantics let us trace each visible or audible element to the codes that produce it and control that element directly. With code as the common representation, we formulate multimodal generation as a unified code generation task. For example, the entire scene in Figure~\ref{fig:code-overview} is produced by only one code document, including the static setting and the motion of lifting a teacup (vision), the English subtitles (language), and the cartoon character's speech (audio):

\begin{itemize}
  \item \textbf{Vision.} In CodeImage, SVG paths define the geometry of a static image, while different attributes like fill and gradients convey color, lighting, and material. CodeVideo adds motion to these elements with \texttt{<animateTransform>} or CSS keyframes. In Figure~\ref{fig:code-overview}, a \texttt{<path>} traces the outer contour of the cartoon character's head. At 0.83~s, a css keyframe shifts the facial features upward by 21 SVG units, lifting the whiskers. 

  \item \textbf{Language.} For standard multilingual typesetting, a \texttt{<text>} element stores a Unicode string with its font and layout attributes. For artistic calligraphy, \texttt{<path>} elements specify the glyph contours directly, so editing a control point changes the shape of the ink. In Figure~\ref{fig:code-overview}, the \texttt{<text>} element anchors the subtitle at $(256,274)$ in the SVG viewport, while CSS keyframes on its parent group make it visible from 1.067 to 2.633 s.

  \item \textbf{Audio.} CodeAudio provides a unified pure-code representation for audio, including speech, sound effects, and music. We encode the waveform in short, overlapping frames. Within \texttt{<audio>}, we introduce a custom \texttt{<cosine>} element that stores the cosine coefficients for selected frequency bins in one frame. For the remaining bins, \texttt{<band>} elements record how the energy in each frequency band changes over time. The renderer uses both descriptions to synthesize the waveform by summing weighted, windowed cosines across overlapping frames. In the \texttt{<cosine>} entry shown in Figure~\ref{fig:code-overview}, \texttt{at} locates the frame at 3.296~s, \texttt{gainOffsetDb} raises its gain by 12~dB relative to the enclosing group, and \texttt{bins} lists runs of signed, quantized coefficients, each beginning at a specified frequency bin. The dashed blue line shows how the cosine components listed in the excerpt approximate the character's speech.
\end{itemize}

\subsection{Vision}
\label{sec:vision}

\begin{figure}[H]
  \centering
  \includegraphics[width=\linewidth]{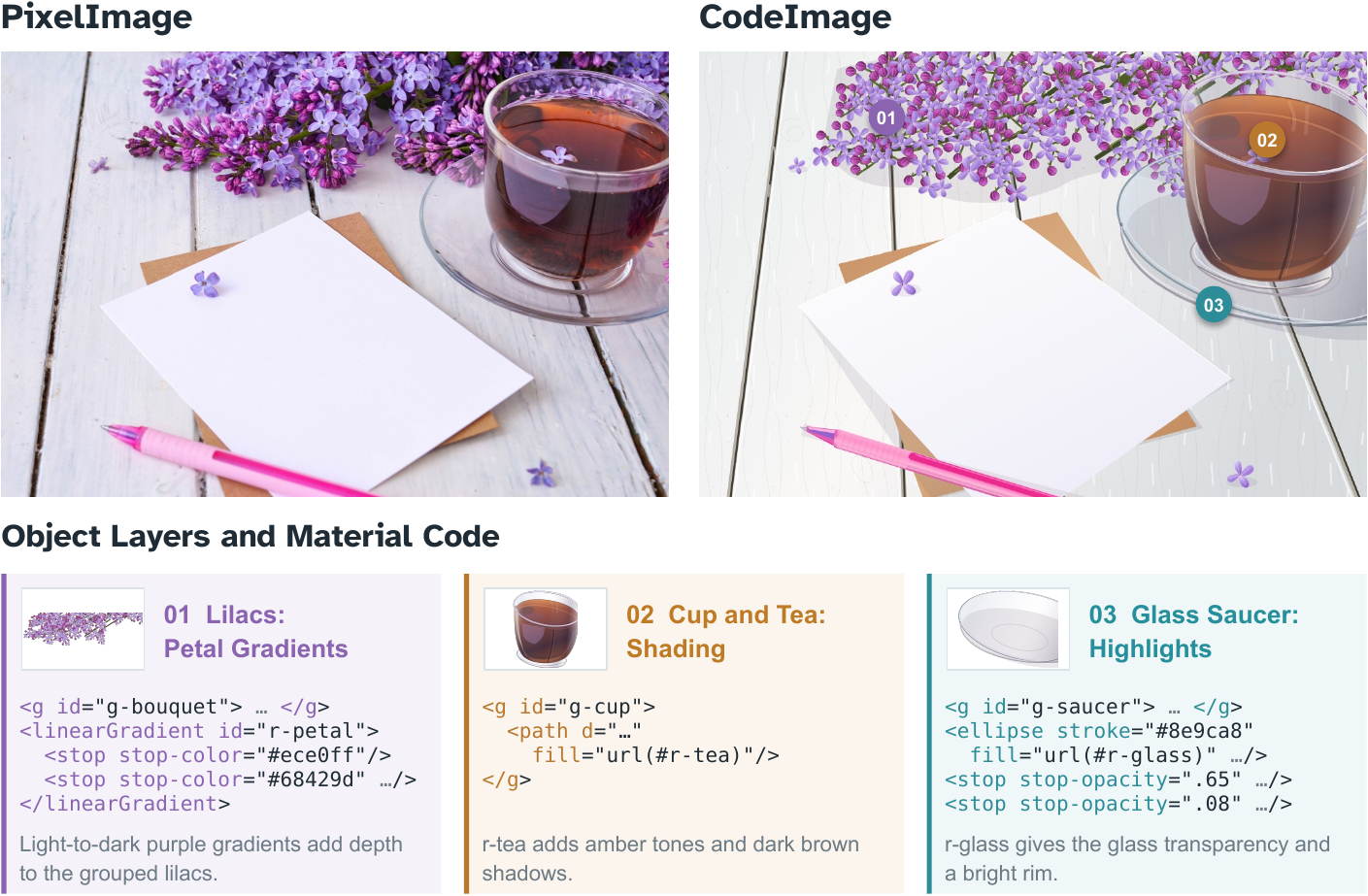}
  \caption{CodeImage representation of a lilac-and-tea scene. The reference photograph and its CodeImage rendering are shown alongside the object layers and code for the lilac petal gradients, amber tea, and highlights on the glass saucer.}
  \label{fig:image-method}
\end{figure}

\paragraph{Images.}
An SVG group collects the parts of an object. Paths and primitives define its geometry, while fills, strokes, gradients, and opacity determine how it appears when composited with other objects. Figure~\ref{fig:image-method} pairs a photograph of lilacs and tea with its vector rendering. The \texttt{g-bouquet} group uses a \texttt{<linearGradient>} that shades the petals from pale to dark purple. In \texttt{g-cup}, the tea path references an amber-to-brown gradient that darkens the liquid. In \texttt{g-saucer}, an ellipse combines a visible rim with a partially transparent fill. Editing the opacity stops in the glass gradient changes how much of the background shows through the saucer.

\begin{figure}[H]
  \centering
  \includegraphics[width=\linewidth]{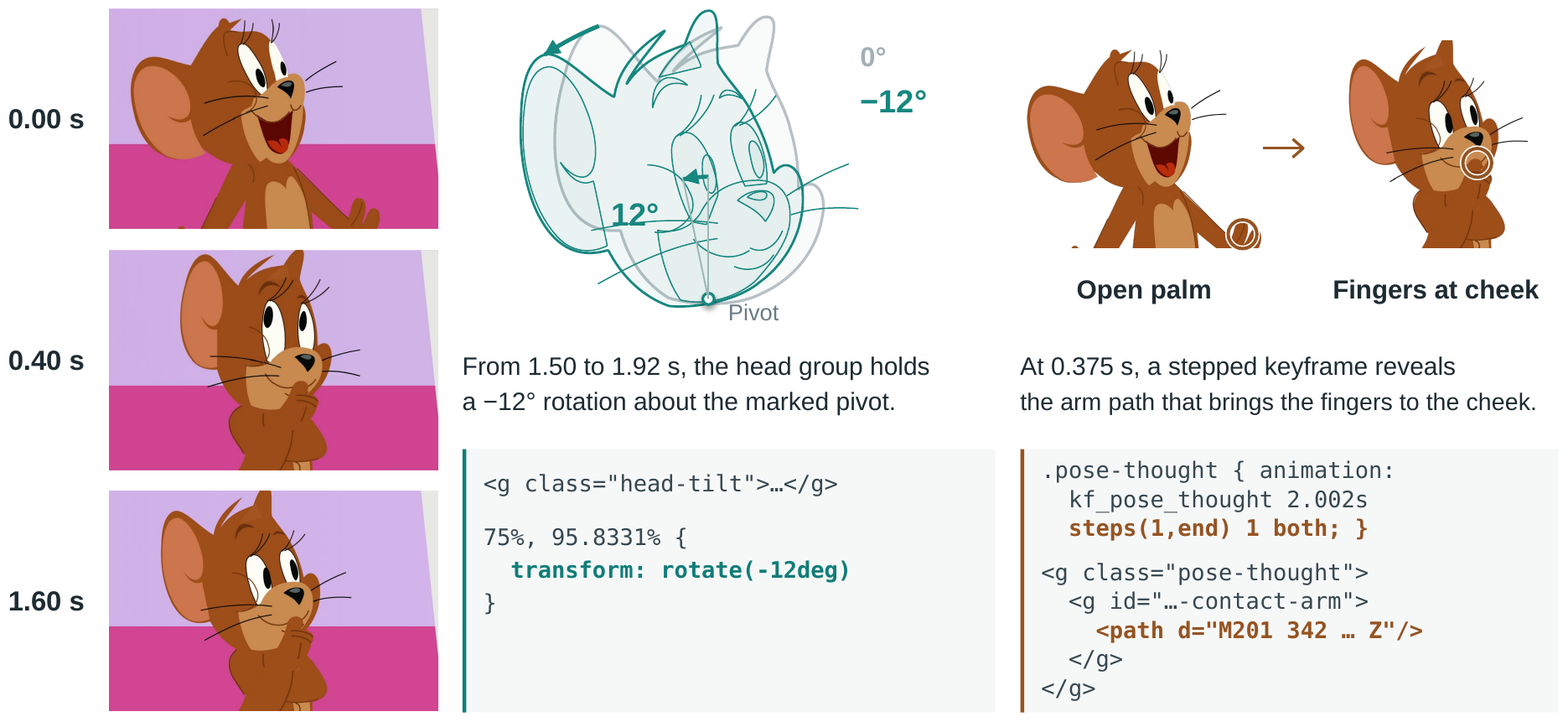}
  \caption{A hand-to-cheek gesture in CodeVideo. The three rendered frames (left) combine a rotation of the head about a fixed pivot (center) with a timed switch between two arm drawings (right).}
  \label{fig:animation-method}
\end{figure}

\paragraph{Videos.}
CodeVideo animates SVG objects by changing a group's transform or switching which paths are visible. The left column of Figure~\ref{fig:animation-method} shows three frames of a hand-to-cheek gesture at 0.00, 0.40, and 1.60~s. As shown in the center column, a CSS keyframe rotates the entire \texttt{head-tilt} group about the marked pivot and holds the $-12^\circ$ tilt from approximately 1.50 to 1.92~s. The right column shows how the hand changes shape. At 0.375~s, a stepped keyframe with \texttt{steps(1,end)} reveals the \texttt{pose-thought} group. Its arm path places the fingertips at the cheek, producing the pose already visible at 0.40~s.

\subsection{Language}
\label{sec:language}

\begin{figure}[H]
  \centering
  \includegraphics[width=\linewidth]{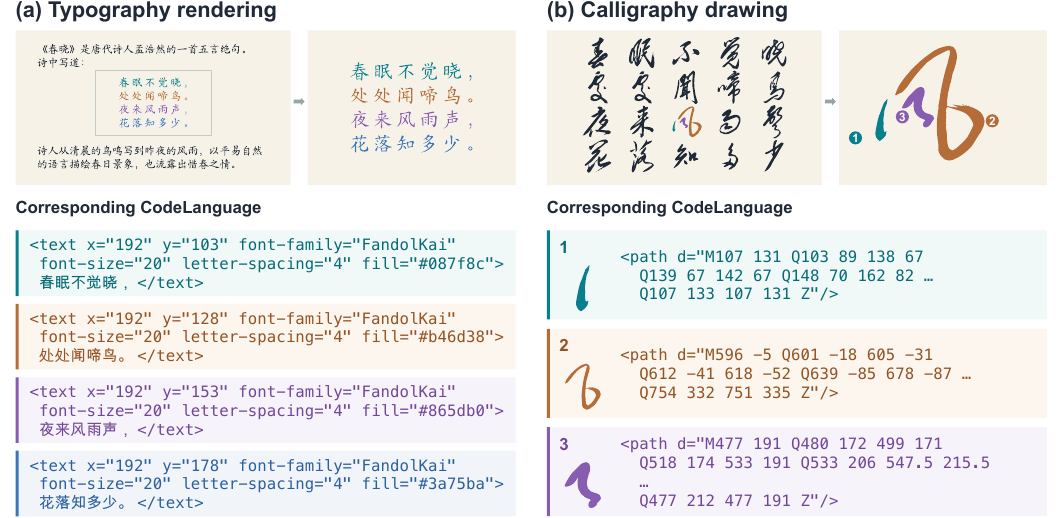}
  \caption{Two code representations of language. (a) Each line of the poem is stored as a character string with font, position, spacing, and color attributes. (b) Three numbered contours of a calligraphic glyph are paired with their corresponding SVG paths.}
  \label{fig:language-method}
\end{figure}

\paragraph{Typography rendering.}
For multilingual text, a \texttt{<text>} element stores a Unicode string together with its position, font family, size, spacing, and fill. The renderer uses the selected font to shape and place the glyphs. Figure~\ref{fig:language-method}(a) shows four lines of a Chinese poem set in \texttt{FandolKai}. All four lines start at the same horizontal coordinate and use the same letter spacing. Their vertical positions and fill colors vary by line. Replacing the characters edits the poem, while changing the font or spacing edits its typography.

\paragraph{Calligraphic drawing.}
To specify the shape of the ink directly, we can also represent the glyph as filled SVG paths. Figure~\ref{fig:language-method}(b) pairs three contours of one calligraphic character with their corresponding code path. In each excerpt, \texttt{M} sets the starting point, \texttt{Q} traces a quadratic B\'ezier segment, and \texttt{Z} closes the contour. Moving a control point changes the curvature of the corresponding ink boundary. 

\subsection{Audio}
\label{sec:audio}

\begin{figure}[H]
  \centering
  \includegraphics[width=\linewidth]{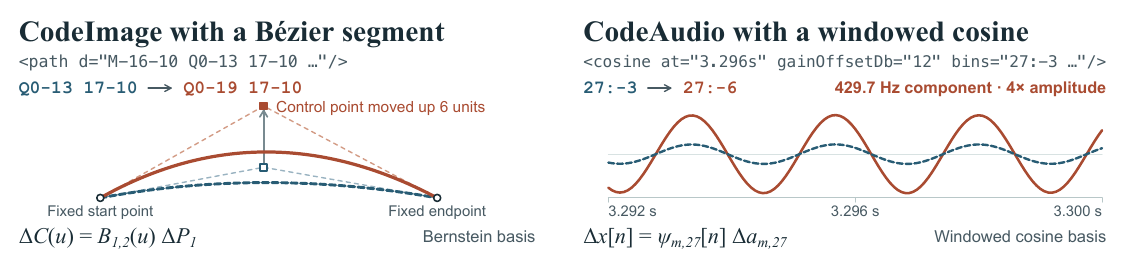}
  \caption{Editing a quadratic B\'ezier segment and a windowed cosine. Moving the interior control point up by six SVG units raises the midpoint of the curve by three units while both endpoints stay fixed (left). At 3.296~s, changing \texttt{27:-3} to \texttt{27:-6} at fixed gain quadruples the amplitude of the 429.7~Hz component (right).}
  \label{fig:vision-audio-bases}
\end{figure}

\paragraph{From CodeImage to CodeAudio.}
Inspired by the way CodeImage fits spatial contours with B\'ezier segments, we designed CodeAudio to approximate overlapping frames of a waveform with weighted sums of windowed cosines. Figure~\ref{fig:vision-audio-bases} shows how each basis function shapes the effect of an edit. Raising one control point lifts the middle of the curve, while increasing the magnitude of one cosine coefficient amplifies the corresponding oscillation within a single audio frame.

To trace a B\'ezier segment, the CodeImage renderer weights its control points with Bernstein polynomials. CodeAudio models each frame of the waveform as the sum of a main component and a background component. The main component is a weighted sum of windowed cosines at selected frequency bins. Each bin identifies a cosine frequency, and its signed coefficient gives the weight of that cosine in the sum. To represent the background component, CodeAudio records how the background energy in each frequency band changes over time. The decoder uses these values to fill bins whose main coefficient is zero. 

A B\'ezier segment of degree $d$ has $d+1$ control points. As the parameter $u$ runs from 0 to 1, the point $\mathbf C(u)$ traces the segment from start to end. For audio, $m$ indexes the overlapping frames and $n$ indexes samples in the output waveform. The value $\widehat{x}^{\mathrm{main}}_m[n]$ is the contribution of the selected cosines in frame $m$ to output sample $n$.
\begin{equation}
  \mathbf C(u)=\underbrace{\sum_{i=0}^{d} B_{i,d}(u)\,\mathbf P_i}_{\text{SVG segment}},
  \qquad
  \widehat{x}^{\mathrm{main}}_m[n]=\underbrace{\sum_{k\in\mathcal K_m}\psi_{m,k}[n]\,\widehat{a}_{m,k}}_{\text{CodeAudio main component}} .
  \label{eq:svg-audio-bases}
\end{equation}
On the left, $B_{i,d}(u)=\binom{d}{i}(1-u)^{d-i}u^i$ determines how much control point $\mathbf P_i$ contributes at position $u\in[0,1]$ along the segment. For a quadratic segment, the interior control point has weight $B_{1,2}(u)=2u(1-u)$. This weight vanishes at both ends and reaches $1/2$ at the midpoint. Moving the point up by six units therefore raises the midpoint by three while both endpoints stay fixed.

\paragraph{The windowed cosine basis.}
On the right of Eq.~\eqref{eq:svg-audio-bases}, $\mathcal K_m$ contains the bins with nonzero main coefficients in frame $m$, and $\widehat{a}_{m,k}$ is the decoded weight of bin $k$. Our code-oriented discrete cosine transform (C-DCT) uses the modified discrete cosine transform (MDCT)~\cite{princen1987mdct} with a window of $2N$ samples and a hop of $N$ samples. After the decoder trims one leading hop, frame $m$ starts at output sample $(m-1)N$. At output sample $n$, its local offset is $r=n-(m-1)N$. For $0\leq r<2N$, the basis function is
\begin{equation}
  \psi_{m,k}[n]=w[r]\cos\!\left[\frac{\pi}{N}\left(r+\tfrac12+\tfrac N2\right)\left(k+\tfrac12\right)\right],
  \qquad w[r]=\sin\!\left[\frac{\pi}{2N}\left(r+\tfrac12\right)\right].
  \label{eq:audcode-cosine}
\end{equation}
At sample rate $f_s$, bin $k$ has center frequency $f_k=(k+\tfrac12)f_s/(2N)$. The sine window tapers the oscillation at both ends, and the basis function is zero outside the window. Moving a control point by $\Delta\mathbf P_i$ displaces the curve by $B_{i,d}(u)\,\Delta\mathbf P_i$. Likewise, with the same active bins and gains, changing one decoded weight by $\Delta\widehat a_{m,k}$ changes the waveform by $\psi_{m,k}[n]\,\Delta\widehat a_{m,k}$.

\begin{figure}[t]
  \centering
  \includegraphics[width=\linewidth]{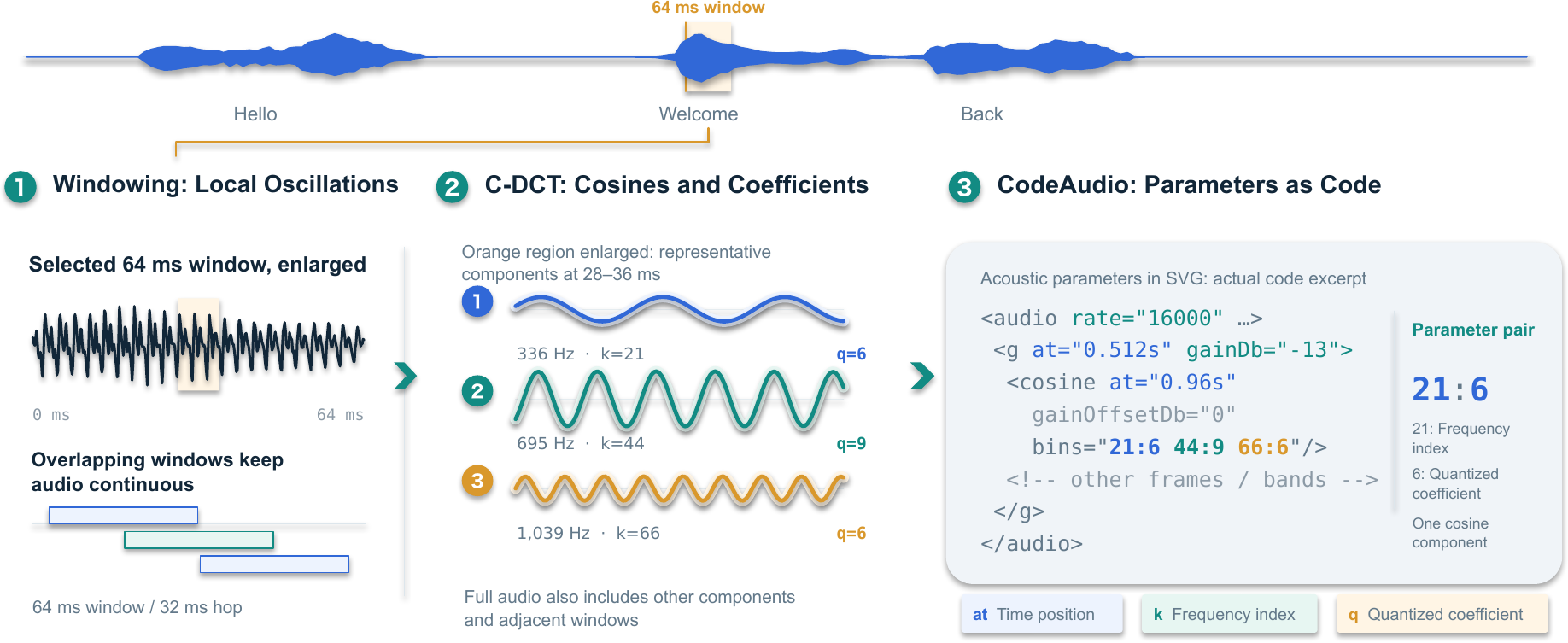}
  \caption{C-DCT encoding of audio in CodeAudio. The waveform is divided into 64\,ms windows spaced 32\,ms apart. In the highlighted window, the colors connect three cosine components to their bin indices and signed quantized coefficients.}
  \label{fig:audio-method}
\end{figure}

\paragraph{Encoding the coefficients.}
CodeAudio represents speech, sound effects, and music with a custom \texttt{<audio>} element. In the main component, each \texttt{<cosine>} row carries an absolute frame address (\texttt{at}) on the hop grid. In \texttt{bins}, each run starts with a bin index followed by up to 16 signed quantized coefficients for consecutive bins. Figure~\ref{fig:audio-method} shows a speech frame. At 16\,kHz with $N=512$, the hop is 32\,ms and the window spans 64\,ms around that address. The three bin--coefficient pairs highlighted in the figure, \texttt{21:6}, \texttt{44:9}, and \texttt{66:6}, describe components near 336, 695, and 1,039~Hz. In the background component, 11 fixed frequency bands store envelope knots as time--dB pairs. The decoder interpolates each envelope in dB and uses a random sequence to fill bins whose main coefficient is zero.

\paragraph{Gain control and playback.}
Main component rows are grouped in spans of 16 frames. Each row adds its \texttt{gainOffsetDb} to the group base \texttt{gainDb} to obtain the gain $g_m$ in decibels. In Figure~\ref{fig:audio-method}, the frame at 0.960~s inherits $-13$~dB from its group and adds 0~dB. In the q9 profile, the decoder converts a stored integer $q_{m,k}\in\{-9,\ldots,9\}$ to the weight in Eq.~\eqref{eq:svg-audio-bases} by
\begin{equation}
  \widehat{a}_{m,k}=\operatorname{sgn}(q_{m,k})\,10^{g_m/20}\left(\frac{|q_{m,k}|}{9}\right)^2 .
  \label{eq:quantization}
\end{equation}
In Figure~\ref{fig:vision-audio-bases}, changing \texttt{27:-3} to \texttt{27:-6} quadruples the amplitude of the 429.7~Hz component by Eq.~\eqref{eq:quantization}. For playback, a fixed JavaScript decoder overlap-adds the windowed contributions of both components, discards the leading hop, and returns the declared number of samples. If peak limiting is enabled and the waveform exceeds the threshold, the decoder scales the entire output down.

\section{Unified Multimodal Code Generation}
\label{sec:experiments}

\framework{} represents language, vision, and audio as executable code, eliminating the representational gap. Meanwhile, the code is interpretable because its elements have explicit rendering semantics. A text element specifies a subtitle's wording, a path traces an object's contour, keyframes control its motion, and a cosine coefficient weights a frequency component within an audio frame. This shared representation lets us formulate different multimodal generation tasks as unified conditional code generation.
\clearpage
\subsection{NaturalLanguage-to-CodeLanguage}
\begin{figure}[H]
  \centering
  \includegraphics[width=\linewidth,height=0.72\textheight,keepaspectratio]{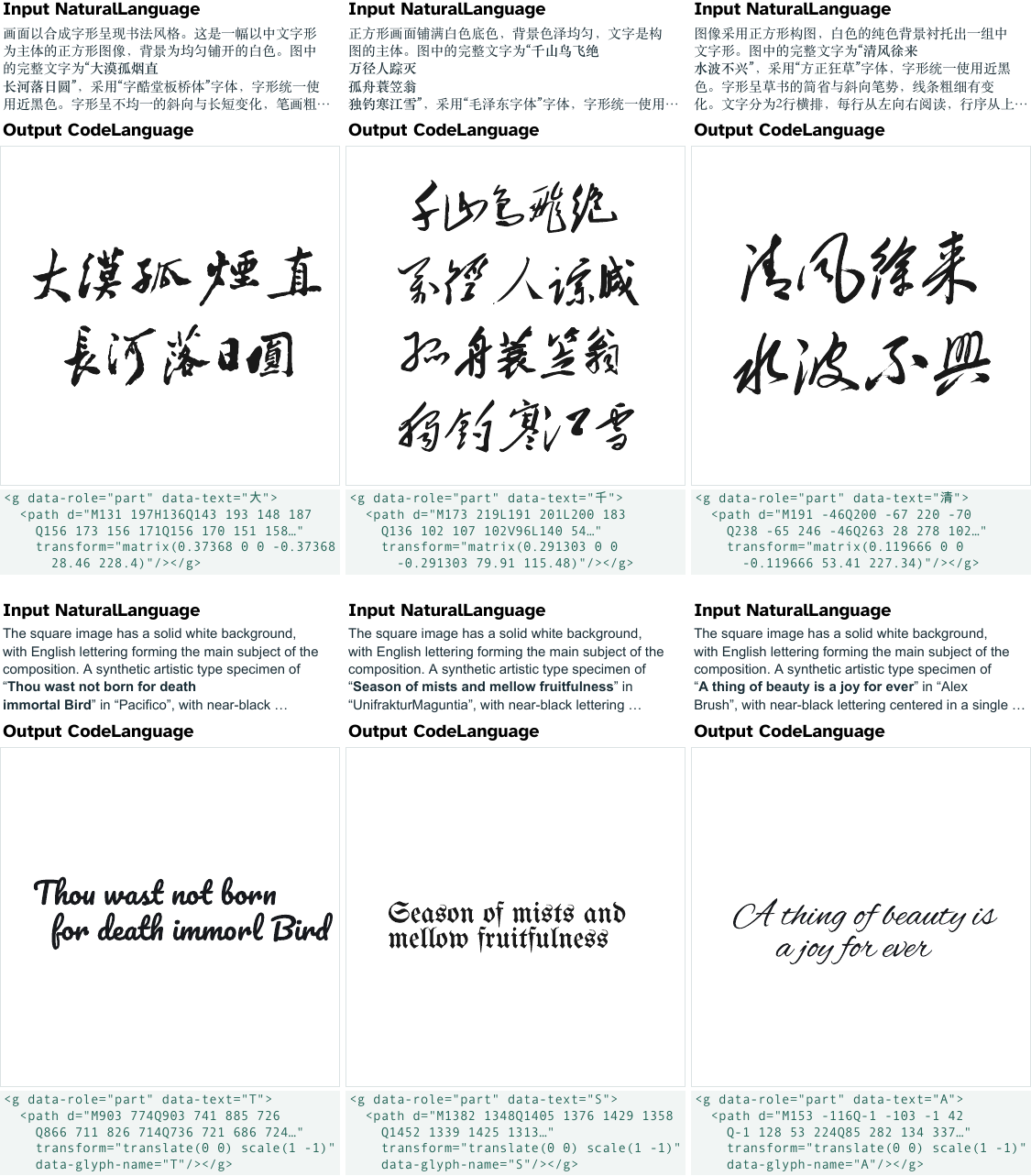}
  \caption{\textbf{NaturalLanguage-to-CodeLanguage results.} Six prompts specify Chinese calligraphy or English lettering. Each example shows the rendered text and an excerpt of the SVG path for its first character.}
  \label{fig:qual-text-to-lancode}
\end{figure}

Figure~\ref{fig:qual-text-to-lancode} shows the contour-based form of CodeLanguage described in Section~\ref{sec:language}. In the opening couplet, \texttt{data-text} identifies the first character, and the \texttt{Q} commands in its path trace the curved edges of the ink. The translation $(28.46,228.4)$ in the path's transform matrix places the glyph at the start of the upper line. In the English word \emph{Thou}, moving a control point in the path labeled \texttt{T} changes only the outline of the initial letter.

\clearpage

\subsection{NaturalLanguage-to-CodeImage}
\begin{figure}[H]
  \centering
  \includegraphics[width=\linewidth,height=0.78\textheight,keepaspectratio]{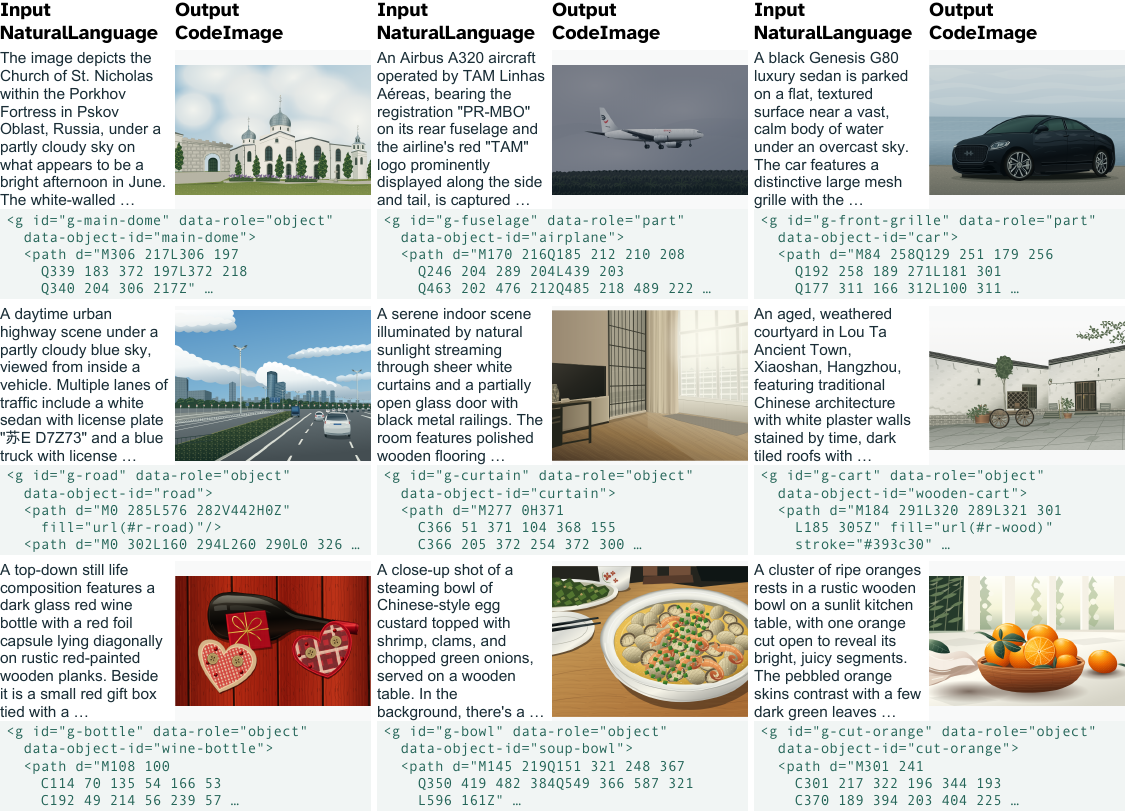}
  \caption{\textbf{NaturalLanguage-to-CodeImage results.} Nine text descriptions are paired with their vector renderings. The code excerpt under each pair identifies a particular object or part, such as the church dome, the car grille, or the cut orange.}
  \label{fig:qual-text-to-imgcode}
\end{figure}

\framework{} generates CodeImage directly from natural-language descriptions. The nine vector renderings in Figure~\ref{fig:qual-text-to-imgcode} span indoor scenes, outdoor views of buildings and traffic, and tabletop still lifes. Named SVG groups connect objects and parts mentioned in the prompts to the paths that draw them. In the fruit still life, the prompt calls for one orange to be cut open, and cubic B\'ezier curves in \texttt{g-cut-orange} trace its outline. In the sedan scene, the path in \texttt{g-front-grille} uses \texttt{Q} to round the upper right corner of the grille and \texttt{L181 301} to draw the slanted edge below it.

\clearpage

\subsection{NaturalLanguage-PixelImage-to-CodeImage}
\begin{figure}[H]
  \centering
  \includegraphics[width=\linewidth,height=0.78\textheight,keepaspectratio]{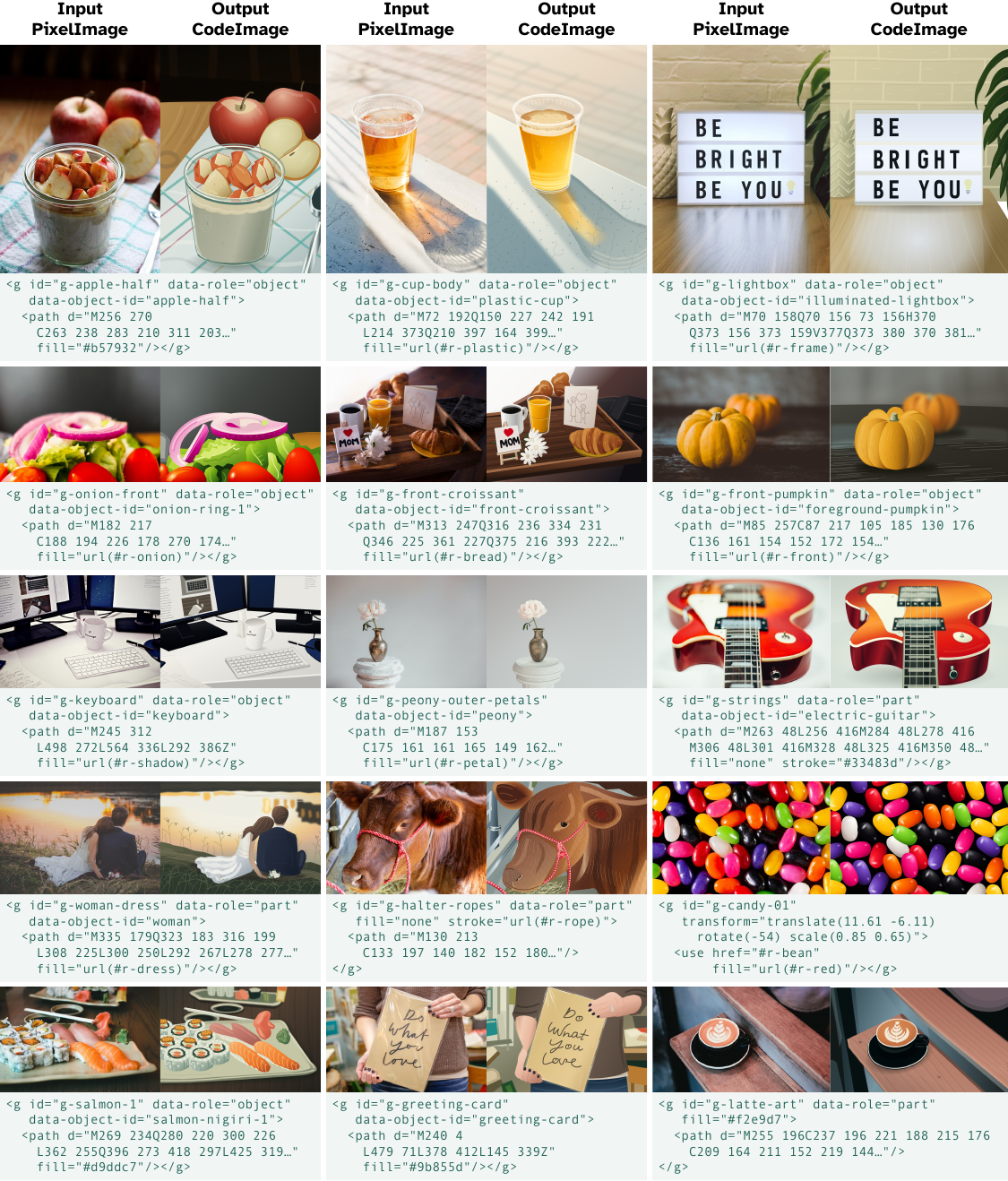}
  \caption{\textbf{NaturalLanguage-PixelImage-to-CodeImage results.} Fifteen reference pixel images are shown beside their CodeImage reconstructions. Each excerpt identifies geometry in the rendering, from the strings of a guitar to one piece of candy.}
  \label{fig:qual-text-image-to-imgcode}
\end{figure}

Given a reference photograph, \framework{} can generate CodeImage that reconstructs the scene. Figure~\ref{fig:qual-text-image-to-imgcode} pairs fifteen pixel-images with their vector renderings, covering subjects such as food, flowers, and everyday objects. The object groups described in Section~\ref{sec:vision} encode the shape and placement of individual parts. In the guitar example, each pair of \texttt{M} and \texttt{L} commands in \texttt{g-strings} draws a separate string along the neck. In the candy example, \texttt{<use>} draws a red candy from the shared \texttt{\#r-bean} outline, and \texttt{rotate(-54)} sets its tilt.

\clearpage
\subsection{NaturalLanguage-to-CodeVideo}
\begin{figure}[H]
  \centering
  \includegraphics[width=\linewidth,height=0.74\textheight,keepaspectratio]{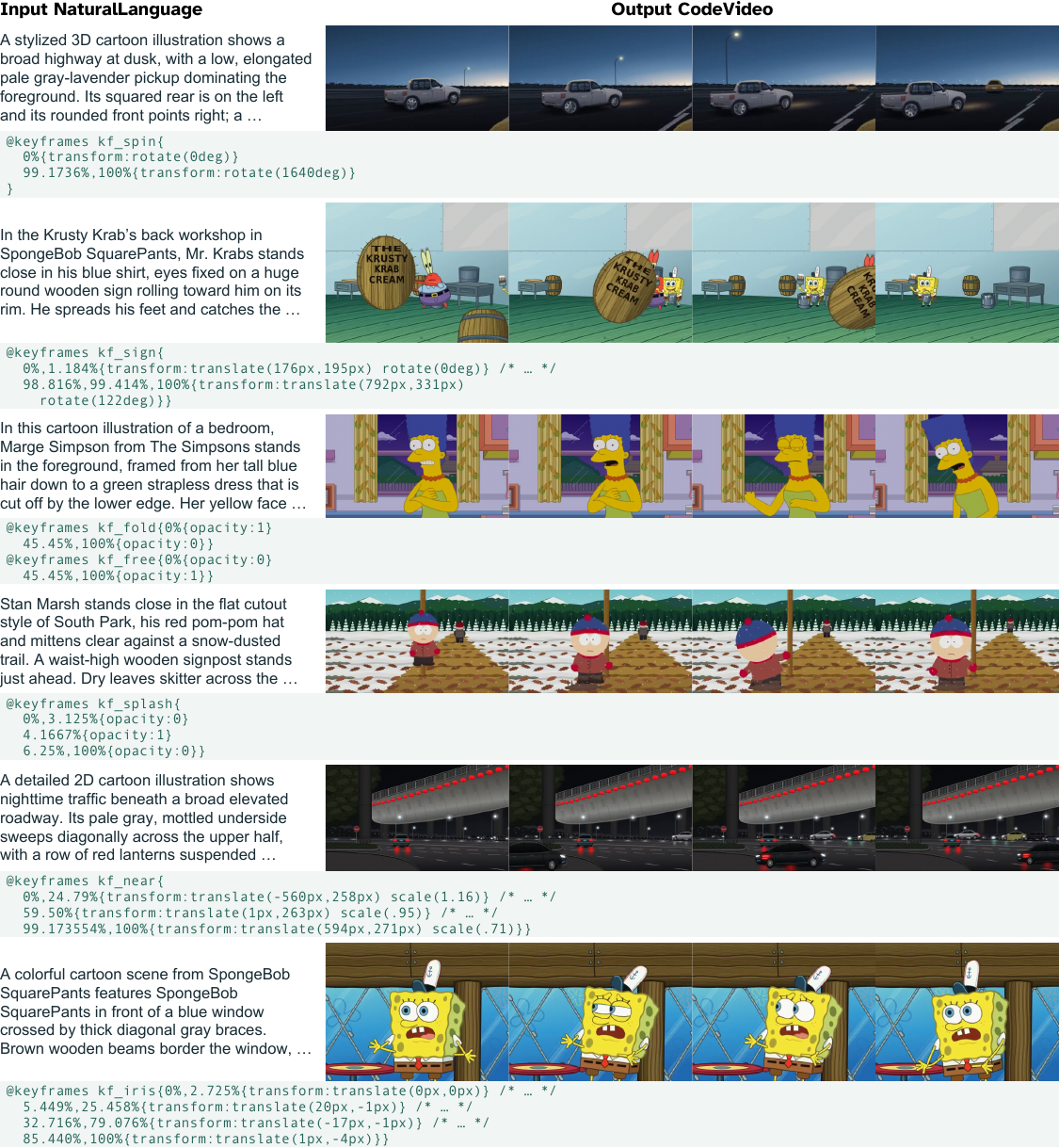}
  \caption{\textbf{NaturalLanguage-to-CodeVideo results.} Each of the six rows pairs a prompt excerpt (left) with four frames rendered from CodeVideo (right). The CSS keyframes beneath each sequence specify how a scene element moves or changes visibility.}
  \label{fig:qual-text-to-vidcode}
\end{figure}

Given a natural-language description alone, \framework{} generates CodeVideo for both the appearance of a scene and the motion of its parts. The examples in Figure~\ref{fig:qual-text-to-vidcode} range from moving traffic to changes in a character's pose or gaze. In the workshop scene, \texttt{kf\_sign} moves the round wooden sign to the right while rotating it from $0^\circ$ to $122^\circ$, making it roll across the frame. In the bedroom scene, two sets of keyframes control which arm pose is visible. At 45.45\% of the animation, \texttt{kf\_fold} hides the folded arms and \texttt{kf\_free} reveals the alternate pose.

\clearpage

\subsection{NaturalLanguage-PixelImage-to-CodeVideo}
\begin{figure}[H]
  \centering
  \includegraphics[width=\linewidth,height=0.68\textheight,keepaspectratio]{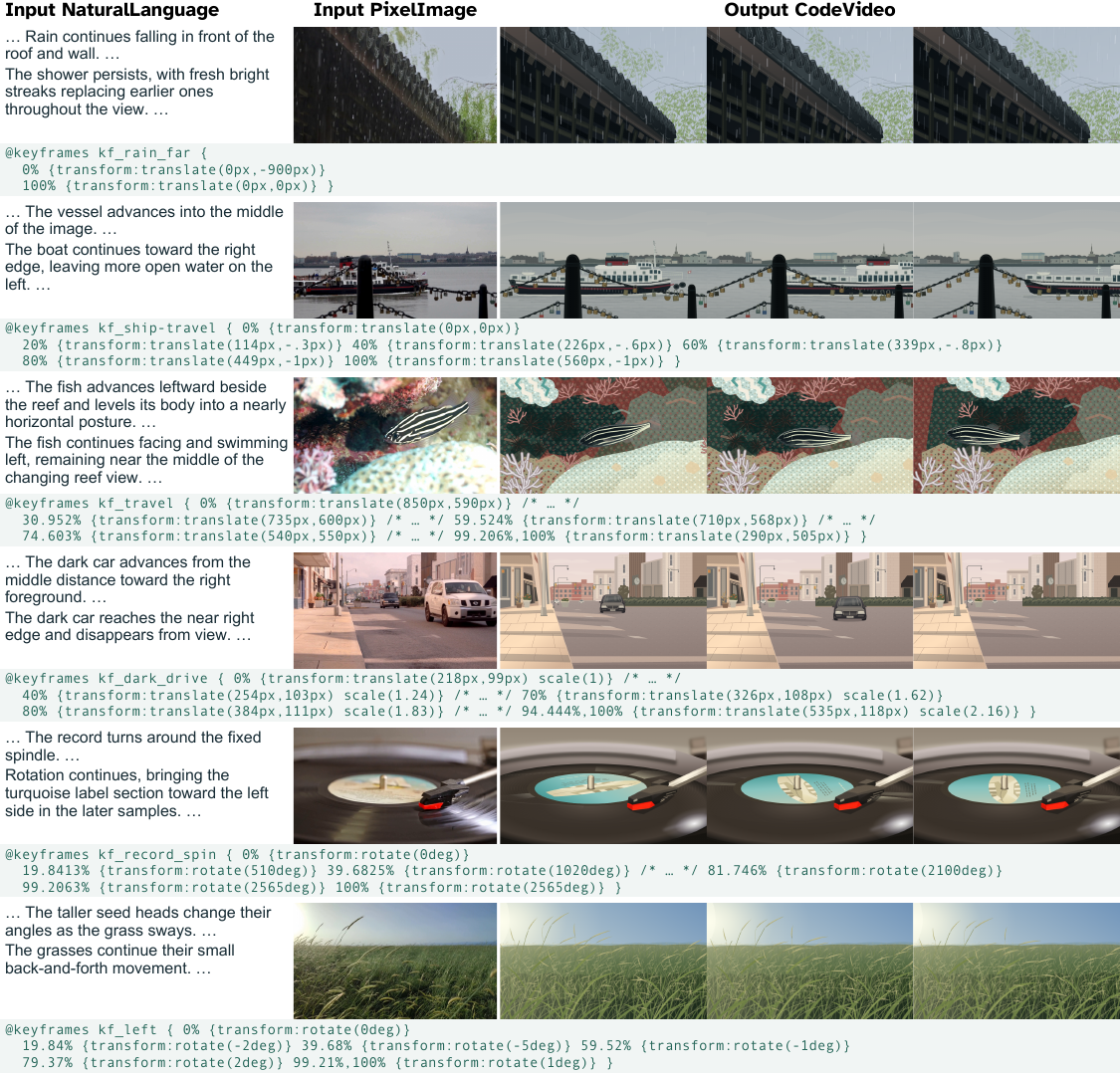}
  \caption{\textbf{NaturalLanguage-PixelImage-to-CodeVideo results.} Six motion descriptions are shown with their input pixel images and three frames rendered from CodeVideo. The CSS keyframes below each sequence describe the motion of a selected scene element.}
  \label{fig:qual-text-image-to-vidcode}
\end{figure}

\framework{} generates CodeVideo from a still image and a description of the desired motion. The image establishes the scene's appearance and layout, while the text specifies which elements move and how. The six animations in Figure~\ref{fig:qual-text-image-to-vidcode} include falling rain, swaying grass, a swimming fish, a spinning record, and two vehicles in motion. In the waterfront scene, the \texttt{kf\_ship-travel} keyframes move the boat 560 pixels to the right behind the foreground chain. In the street scene, \texttt{kf\_dark\_drive} increases the car's horizontal offset from 218 to 535 pixels and its scale from 1 to 2.16, making the car appear to approach the camera as it moves right.

\clearpage

\subsection{NaturalLanguage-PixelVideo-to-CodeVideo}
\begin{figure}[H]
  \centering
  \vspace{-2mm}\includegraphics[width=\linewidth,keepaspectratio]{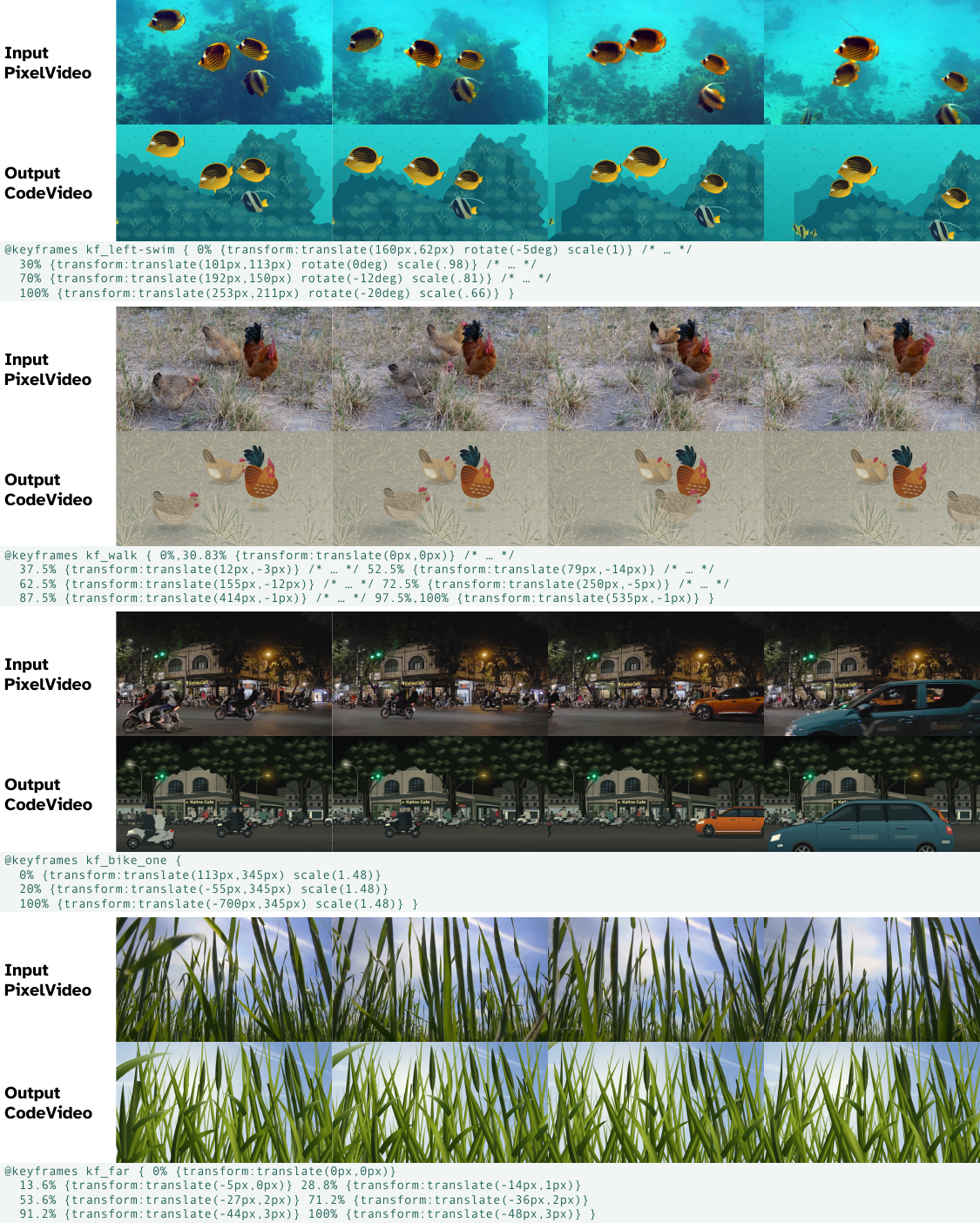}
  \vspace{-4mm}\caption{\textbf{NaturalLanguage-PixelVideo-to-CodeVideo results.} Four pixelvideo-to-CodeVideo cases show reef fish, chickens, nighttime traffic, and grass. For each case, four frames from the reference video appear above four rendered frames, followed by a keyframe excerpt.}
  \label{fig:qual-text-video-to-vidcode}
\end{figure}

Given a reference video, \framework{} can also generate CodeVideo that represents the objects in the scene as SVG shapes and their observed motion as keyframes. Figure~\ref{fig:qual-text-video-to-vidcode} compares frames from four reference clips with their vector renderings, covering reef fish, chickens, nighttime traffic, and grass. In the reef scene, \texttt{kf\_left-swim} rotates the fish and reduces its scale from 1 to 0.66, making it appear to turn and recede. In the chicken scene, \texttt{kf\_walk} holds the hen in place for the first 30.83\% of the clip, then moves it in front of the rooster. Its horizontal offset reaches 535 pixels by the 97.5\% keyframe.

\clearpage
\subsection{NaturalLanguage-to-CodeAudio}
\begin{figure}[H]
  \centering
  \includegraphics[width=\linewidth,height=0.74\textheight,keepaspectratio]{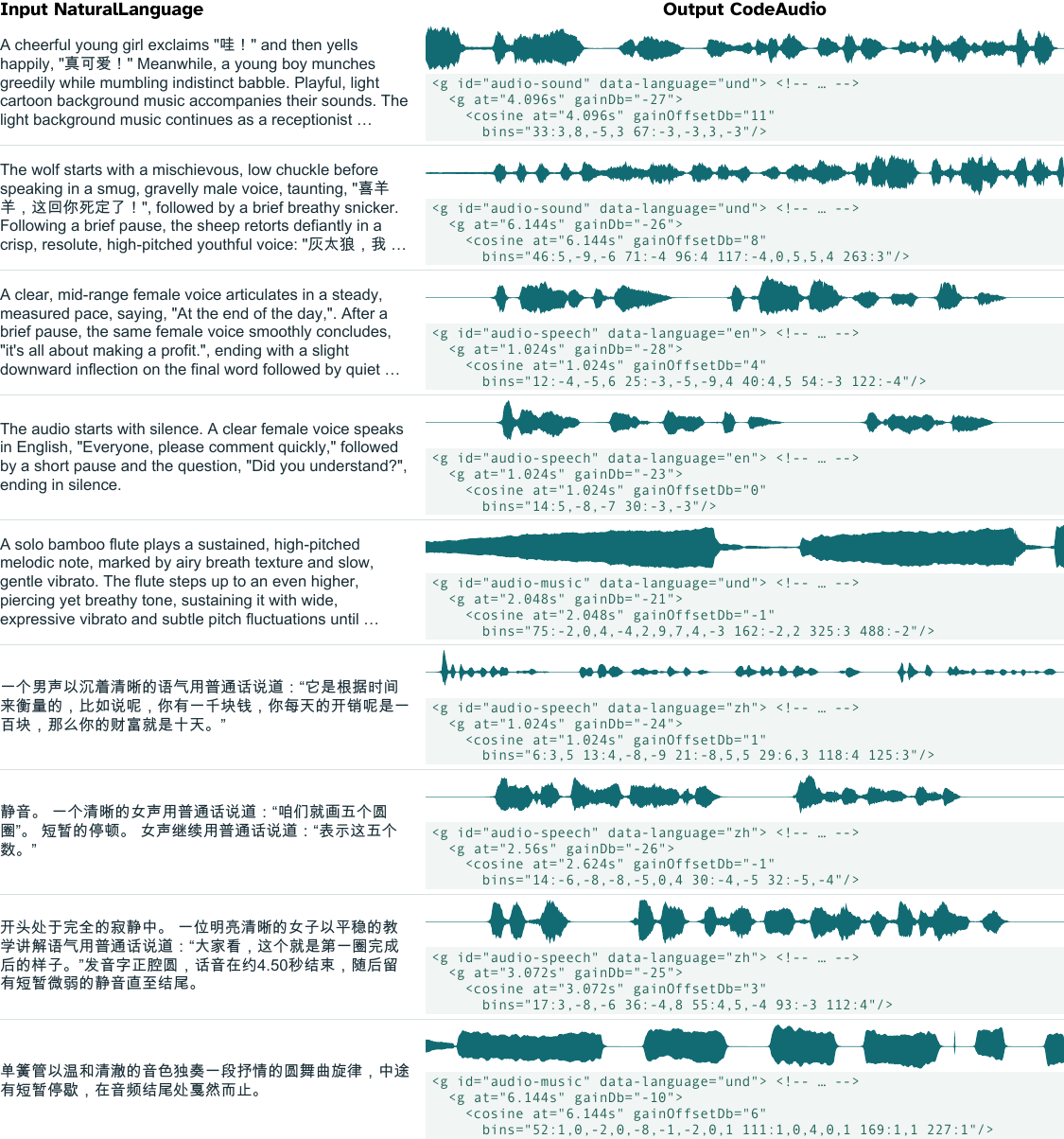}
  \caption{\textbf{NaturalLanguage-to-CodeAudio results.} Nine prompts cover English and Mandarin speech, cartoon scenes with voices and sound effects, and solo flute and clarinet. Each row pairs a prompt (left) with the synthesized waveform and a CodeAudio excerpt for one frame (right).}
  \label{fig:qual-text-to-audcode}
\end{figure}

\framework{} generates CodeAudio from natural-language descriptions of speech, sound effects, and music. In the fourth row of Figure~\ref{fig:qual-text-to-audcode}, a quiet interval separates the two phrases, matching the requested pause before the question \emph{Did you understand?} In the speech frame at 1.024~s, \texttt{14:5,-8,-7} assigns quantized coefficients of $5$, $-8$, and $-7$ to frequency bins 14 through 16. The bamboo flute in the next row uses the same frame structure for sustained notes. At 2.048~s, the frame offset of $-1$~dB combines with the group gain of $-21$~dB to give a frame gain of $-22$~dB.

\clearpage

\subsection{NaturalLanguage-to-CodeVideo-CodeAudio}
\begin{figure}[H]
  \centering
  \includegraphics[width=\linewidth,height=0.78\textheight,keepaspectratio]{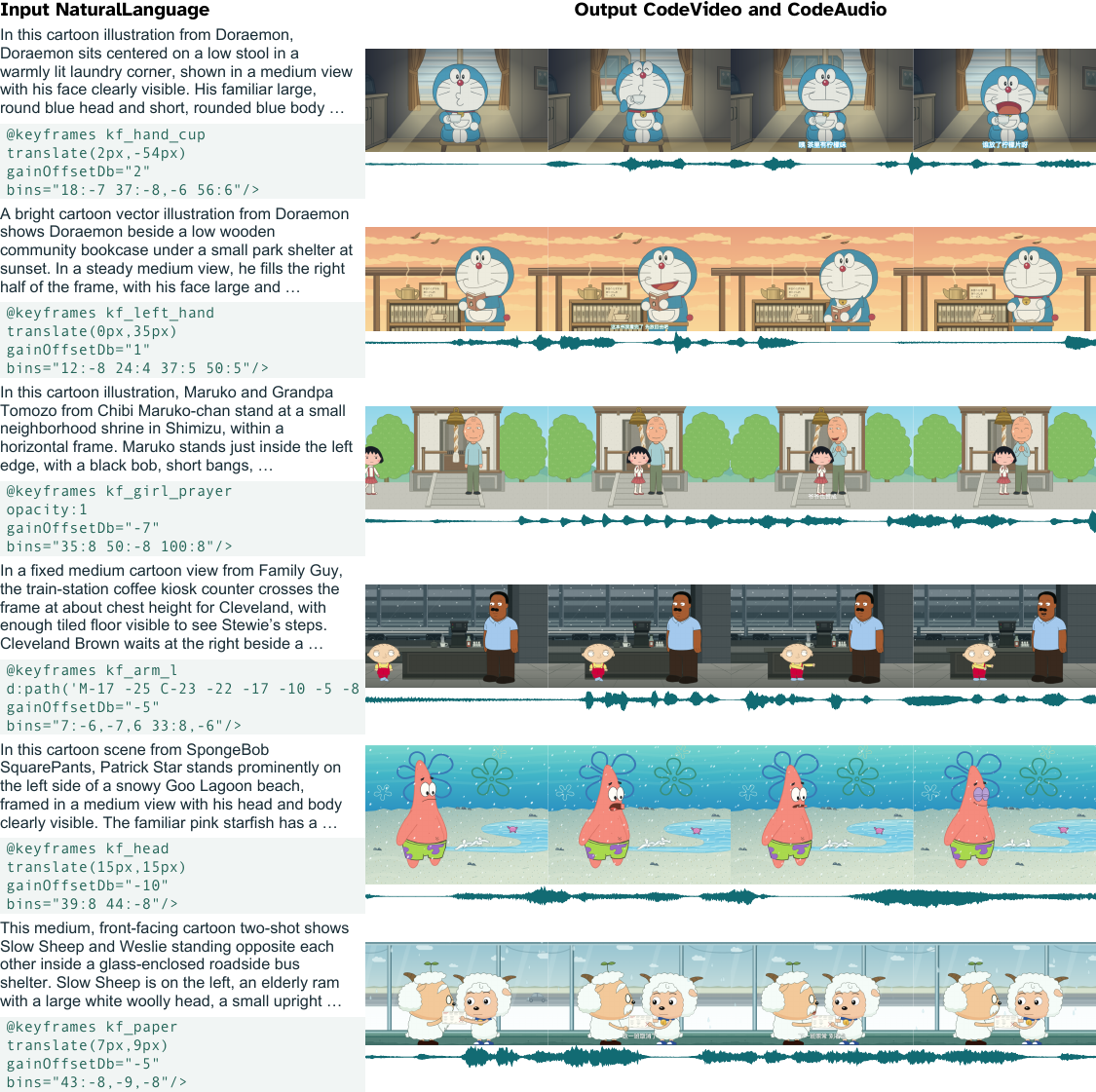}
  \caption{\textbf{NaturalLanguage-to-CodeVideo-CodeAudio results.} Six natural language prompts generate audiovisual scenes. Each row contains visual and acoustic code excerpts, four frames rendered from CodeVideo, and the waveform synthesized from CodeAudio.}
  \label{fig:qual-text-to-vidcode-audcode}
\end{figure}

From a text prompt alone, \framework{} generates CodeVideo for the animation and CodeAudio for its soundtrack in a single code document. The six cartoon scenes in Figure~\ref{fig:qual-text-to-vidcode-audcode} range from a train-station coffee kiosk to a snowy beach. In the teacup scene, the prompt calls for a sip and a spoken question about the taste of lemon. The \texttt{kf\_hand\_cup} keyframes apply \texttt{translate(2px,-54px)} to lift the hand and cup toward the character's face. In one soundtrack frame, \texttt{37:-8,-6} stores the quantized weights of two windowed cosines, $-8$ for frequency bin~37 and $-6$ for bin~38.

\clearpage

\subsection{NaturalLanguage-PixelImage-to-CodeVideo-CodeAudio}
\begin{figure}[H]
  \centering
  \vspace{-4mm}\includegraphics[width=\linewidth,height=0.78\textheight,keepaspectratio]{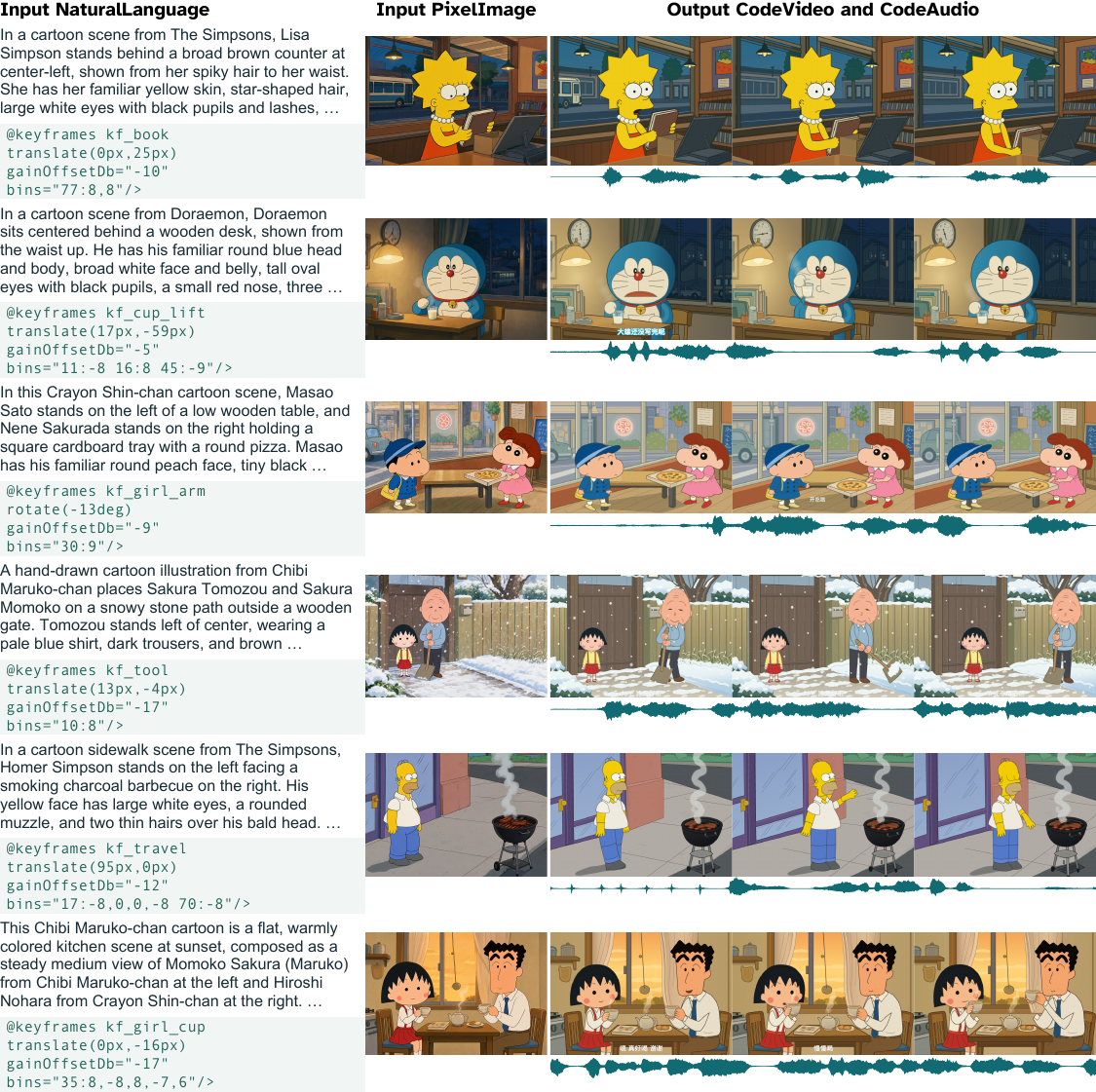}
  \caption{\textbf{NaturalLanguage-PixelImage-to-CodeVideo-CodeAudio results.} Six image-conditioned audiovisual cases. Each row shows the prompt and reference pixel image, three rendered frames, and the synthesized waveform. The excerpts pair a visual keyframe with the gain offset and cosine bins of one audio frame.}
  \label{fig:qual-text-image-to-vidcode-audcode}
\end{figure}

As shown in Figure~\ref{fig:qual-text-image-to-vidcode-audcode}, given a reference image and a natural language prompt, \framework{} generates CodeVideo and CodeAudio for the depicted scene. The image establishes the characters' appearance and positions, while the prompt guides the action and sound. At the counter, the reference image shows a girl holding a book above a box, and the generated \texttt{kf\_book} keyframes lower the book by 25 pixels as requested. In the soundtrack excerpt, \texttt{77:8,8} gives frequency bins~77 and~78 the same quantized weight, and \texttt{gainOffsetDb="-10"} sets the gain for that audio frame 10~dB below the group gain (Section~\ref{sec:audio}).

\section{Conclusion}
\label{sec:conclusion}

\framework{} addresses the representational gap across vision, language, and audio by expressing all three entirely in code. Each code element has explicit semantics. A text element specifies the wording of a subtitle, a path traces an object's contour, and a cosine coefficient sets the weight of a frequency component within an audio frame. With this shared representation, we formulate diverse multimodal tasks, including NaturalLanguage-to-CodeImage and NaturalLanguage-PixelImage-to-CodeVideo-CodeAudio, as instances of a single code generation problem. We believe this pure-code representation could form the basis of a new paradigm for unified multimodal understanding and generation.

\section*{Authors}
% Core Contributor: Zekai Zhang, Yanran Zhang, Shengming Yin,  Kun Yan, Xiao Xu, Dayiheng Liu, Bo Zheng,  Chenfei Wu\thanks{Corresponding author: \href{mailto:fulai.hr@alibaba-inc.com}{\texttt{fulai.hr@alibaba-inc.com}}.}

Core Contributor: Zekai Zhang, Yanran Zhang, Shengming Yin, Kun Yan, Xiao Xu, Dayiheng Liu, Bo Zheng, Chenfei Wu\authorsymbolnote{\authormailmark}{Corresponding author: \href{mailto:fulai.hr@alibaba-inc.com}{\texttt{fulai.hr@alibaba-inc.com}}.}

Contributor\authorsymbolnote{*}{Alphabetical order.}: Binxuan Zhao, Chenyang Zhu, Donghao Zhou, Jie Zhang, Kaiyuan Gao, Lihan Jiang, Min Zhou, Ningyuan Tang, Rui Song, Shiyan Du, Shuo Cao, Xiaoyue Chen, Yan Shu, Yitong Wang, Yuchuan Tian, Yuxiang Chen, Zhendong Wang, Zhening Liu, Zhouyang Li, Zihao Liu, Zikai Zhou

\bibliographystyle{plain}
\bibliography{references}
\end{document}